\RequirePackage[T1]{fontenc}
\documentclass[letterpaper,10pt,conference]{ieeeconf}
\usepackage{color}
\definecolor{projectblue}{rgb}{0.04,0.26,0.49}
\usepackage{mathptmx,amsmath,amssymb,graphicx,booktabs,cite}
\makeatletter
\let\NAT@parse\undefined
\makeatother
\newcommand{\PaperAuthors}{Minjian Li, Pengcheng Zheng, and Zhang Chen}
\newcommand{\ProjectURL}{https://github.com/yaxley233/Air-Ground-Cooperative-Perception}
\usepackage[hidelinks,pdfauthor={\PaperAuthors},pdftitle={Air-Ground Cooperative Perception of Off-Road Traversability for GNSS-Denied Environments without Prior Maps}]{hyperref}
\newcommand{\RidgeRate}{44.05\%}
\newcommand{\RidgeShort}{2.83}
\newcommand{\RidgeSolo}{74.52}
\newcommand{\RidgeSoloDone}{15/18}
\newcommand{\RidgeTeam}{41.69}
\newcommand{\RidgeTeamDone}{18/18}
\newcommand{\SoloCompletions}{31}
\newcommand{\SoloAttempts}{36}
\newcommand{\TeamCompletions}{36}
\newcommand{\TeamAttempts}{36}
\newcommand{\RidgeDelta}{32.83}
\newcommand{\RidgeLower}{11.47}
\newcommand{\RidgeUpper}{54.18}
\newcommand{\RidgePairLow}{12.34}
\newcommand{\RidgePairHigh}{53.40}
\newcommand{\RidgeCommon}{1.49}
\newcommand{\RidgeFailed}{31.59}
\newcommand{\GullyExcluded}{1.23}
\newcommand{\RidgePeak}{7.65}
\newcommand{\TeamTime}{69.01}
\newcommand{\TeamDone}{18/18}

\newcommand{\UnconstrainedTime}{67.12}
\newcommand{\UnconstrainedDone}{18/18}

\newcommand{\SoloTime}{134.13}
\newcommand{\SoloDone}{16/18}

\newcommand{\DirectTime}{121.11}

\newcommand{\RawTime}{116.38}

\newcommand{\RawDiff}{47.37}
\newcommand{\CombinedTime}{139.29}

\newcommand{\TeamFirstAge}{1.72}

\newcommand{\ExtraFirstAge}{2.34}
\newcommand{\ExtraUsed}{650}

\newcommand{\TeamPacketMB}{1.77}
\newcommand{\ExtraPacketMB}{2.92}
\newcommand{\ExtraReceived}{670}
\newcommand{\ExtraFeatureMB}{1.147}
\newcommand{\ShortestPacket}{0.786}
\newcommand{\LongestExtra}{1.559}
\newcommand{\WhereFirst}{180.30}
\newcommand{\ReferenceAccepted}{543}
\newcommand{\TeamTraffic}{54.77}

\newcommand{\LongestPacket}{0.982}
\newcommand{\ShortestExtra}{1.351}
\newcommand{\TeamWait}{1.70}
\newcommand{\SeparateWait}{19.21}
\newcommand{\MaxSeparation}{7.15}

\newcommand{\GapMS}{644}
\newcommand{\UniqueIds}{224}
\newcommand{\GroundDelta}{65.12}
\newcommand{\GroundLower}{47.43}
\newcommand{\GroundUpper}{83.60}
\newcommand{\SeparateDelta}{23.92}
\newcommand{\SeparateLower}{13.22}
\newcommand{\SeparateUpper}{36.96}
\newcommand{\RotationDelta}{4.73}
\newcommand{\RotationLower}{-15.89}
\newcommand{\RotationUpper}{24.49}
\newcommand{\ReferenceDelta}{-1.90}
\newcommand{\ReferenceLower}{-9.42}
\newcommand{\ReferenceUpper}{6.06}
\newcommand{\PathVoITime}{79.49}
\newcommand{\PathVoITraffic}{35.49}
\newcommand{\WherePortTime}{84.26}
\newcommand{\WherePortTraffic}{36.87}
\newcommand{\SavedRate}{48.55\%}
\newcommand{\SoloFinished}{120.90}
\newcommand{\EasySaved}{8.08}

\newcommand{\DifficultSaved}{84.34}
\newcommand{\MainPoints}{283,300}

\newcommand{\MainPackets}{556}

\newcommand{\MainFitRate}{98.32\%}

\newcommand{\MainOdomRate}{70.47\%}
\newcommand{\ExactOdomRate}{82.12\%}
\newcommand{\ExactFitRate}{99.44\%}
\newcommand{\AcceptedPoints}{281,767}
\newcommand{\AcceptedScans}{553}
\newcommand{\ByteSaving}{39.1\%}
\newcommand{\ExplicitVolume}{99.90}
\newcommand{\DerivedVolume}{60.86}
\newcommand{\ByteChange}{39.04}

\newcommand{\SoloEDist}{66.26}

\newcommand{\TeamEDist}{62.35}

\newcommand{\SoloMOne}{135.21}

\newcommand{\SoloMDist}{82.34}

\newcommand{\TeamMOne}{27.42}

\newcommand{\TeamMDist}{36.63}

\newcommand{\SoloDDist}{109.45}

\newcommand{\TeamDDist}{68.58}

\newcommand{\SecondSaving}{82.27}

\newcommand{\BeforeShiftCM}{19.14}
\newcommand{\AfterShiftCM}{3.34}
\newcommand{\UsedPackets}{540}

\newcommand{\NearSamples}{13,422}

\newcommand{\NearDirectRate}{90.54\%}
\newcommand{\NearFitRate}{100.00\%}

\newcommand{\FarSamples}{261,691}

\newcommand{\FarDirectRate}{69.39\%}
\newcommand{\FarFitRate}{98.82\%}

\newcommand{\ReplayQueries}{60}
\newcommand{\ReplayCells}{752,265}
\newcommand{\ClosedCells}{299,165}
\newcommand{\BothPlans}{58}

\newcommand{\BeforeOpened}{4.32\%}
\newcommand{\BeforeBlocked}{7.43\%}
\newcommand{\BeforeSteps}{750}
\newcommand{\BeforeCut}{25}
\newcommand{\BeforeAllBlocked}{8.69\%}
\newcommand{\AfterOpened}{2.15\%}
\newcommand{\AfterBlocked}{0.44\%}
\newcommand{\AfterSteps}{1}
\newcommand{\AfterCut}{3}
\newcommand{\AfterAllBlocked}{0.44\%}
\newcommand{\ReplayUpdates}{625}
\newcommand{\VerticalOnly}{1.97\%}
\newcommand{\HorizontalOnly}{6.21\%}

\newcommand{\SceneFigure}{%
\begin{figure}[t]
\centering
\includegraphics[width=\linewidth]{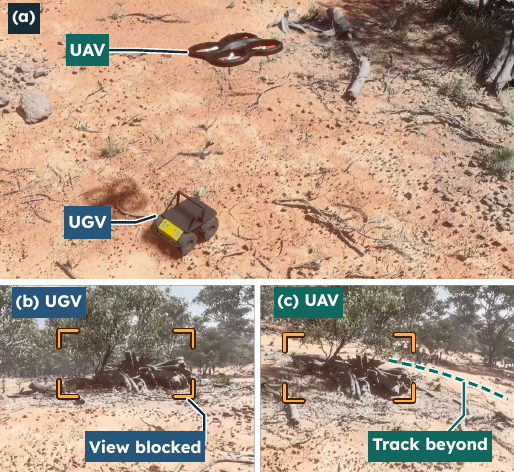}
\caption{Two views of the same tree in simulated woodland. (a) An unmanned aerial vehicle (UAV) flies above an unmanned ground vehicle (UGV). (b) Roots obscure the track from the UGV (brackets). (c) The UAV sees the track curve behind the roots (dashed line).}
\label{fig:scene}
\end{figure}}

\newcommand{\OverviewFigure}{%
\begin{figure*}[t]
\centering
\includegraphics[width=\textwidth]{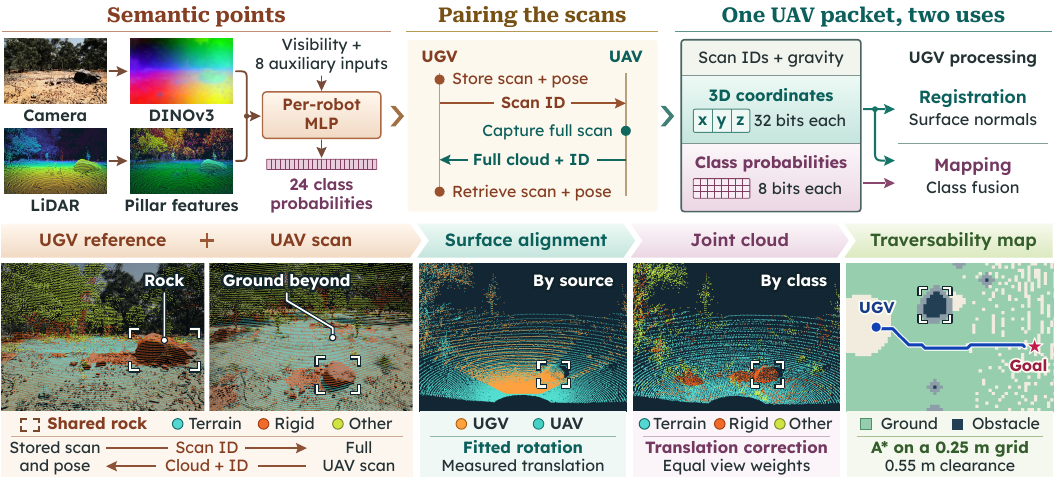}
\caption{Cooperative perception without a prior terrain map. The UGV aligns the scans at shared surfaces such as the rock (brackets). The same transform places the terrain predictions behind the rock on the traversability map. The blue path skirts the rock.}
\label{fig:overview}
\end{figure*}}

\newcommand{\ConstraintFigure}{%
\begin{figure*}[t]
\centering
\includegraphics[width=\textwidth]{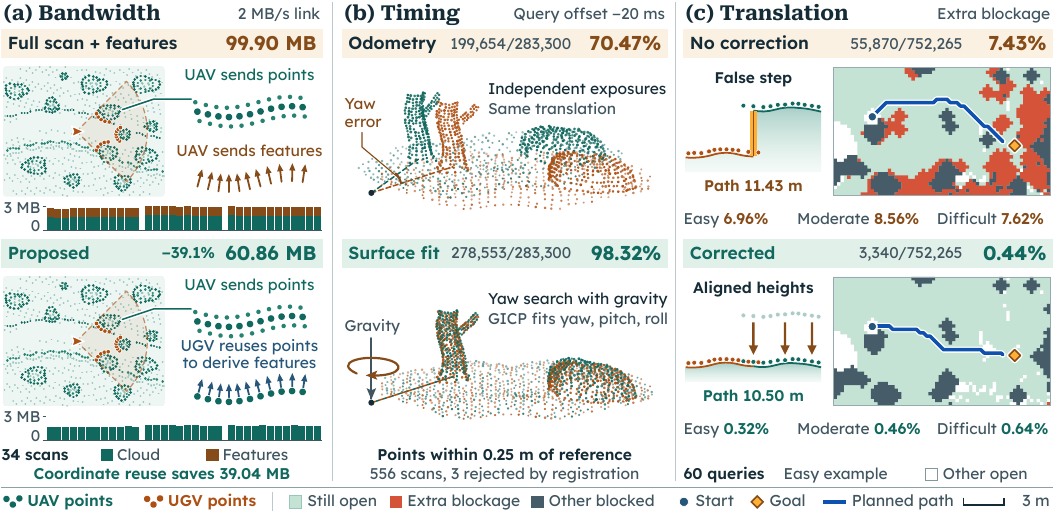}
\caption{Fixed inputs. (a) Both encodings use the same scans. (b) Both rotations use measured translation. (c) Red marks observed ground open with exact translation but blocked on the test map. Extra blockage pools cells across 60 queries. Point clouds and height profiles are schematic.}
\label{fig:constraints}
\end{figure*}}

\providecommand{\BookletSources}{}

\newcommand{\AblationSection}{\ref{sec:ablation}}

\newcommand{\RouteFigure}{%
\begin{figure*}[t]
\centering
\includegraphics[width=\textwidth]{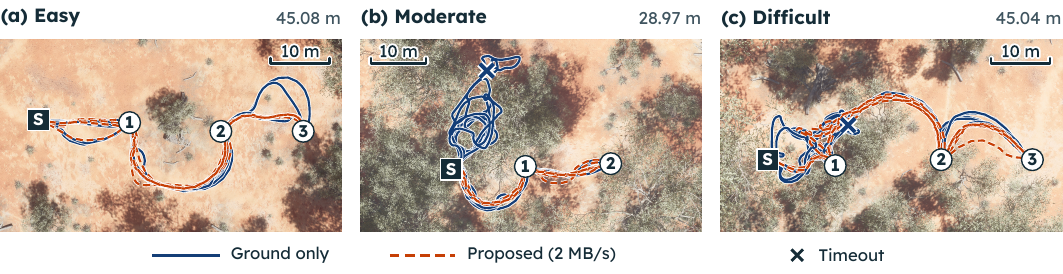}
\caption{Six drives per method on each Rural Australia route. The UGV alone detours before stop 1 on Moderate and after it on Difficult. Lengths sum straight segments from S through the stops. Track projections are approximate on slopes.}
\label{fig:routes}
\end{figure*}}

\title{\vspace{-0.25in}\LARGE\bf Air--Ground Cooperative Perception of Off-Road Traversability\\for GNSS-Denied Environments without Prior Maps\vspace{-0.5em}}
\author{%
  \authorblockN{\PaperAuthors\textsuperscript{*}}
  \authorblockA{Department of Automation, Tsinghua University, Beijing, China\\
  \small\textsuperscript{*}\textit{Corresponding author}\enspace Zhang Chen
  (\href{mailto:cz_da@tsinghua.edu.cn}{cz\_da@tsinghua.edu.cn})}}
\begin{document}
\maketitle
\thispagestyle{empty}
\pagestyle{empty}
\begin{abstract}
An aerial robot can see a track hidden from a ground robot. We study air--ground cooperative perception without a prior terrain map or reliable satellite positioning. To choose a path, the ground robot must locate the track relative to its wheels. Aerial scans and position updates share a limited radio link. Timing and relative position errors can shift the track on the map. To save bandwidth, the ground robot derives registration features from the same aerial semantic point cloud it uses to map traversability. It matches tree trunks and other shared surfaces to estimate rotation and correct the measured displacement between exposures. In two simulated environments, we supplied local motion and noisy relative displacement. Across six woodland routes, the ground robot completed \SoloCompletions{} of \SoloAttempts{} drives alone and all \TeamCompletions{} with aerial support at 2~MB/s. With failures scored at 240~s, mean travel time fell by \SavedRate{} in one environment and \RidgeRate{} in the other.
\par\noindent
{\normalfont\small\textcolor{projectblue}{\href{\ProjectURL}{\ProjectURL}}}
\end{abstract}

\section{Introduction}
An unmanned ground vehicle (UGV) may know the coordinates of its next stop yet lack a terrain map. When a tree blocks its view, the UGV must choose which side to pass. Limited visibility shortens the planning horizon and slows the UGV~\cite{roadrunner}. An unmanned aerial vehicle (UAV) can see past the obstacle~\cite{delmerico,fortin,pace}. In Fig.~\ref{fig:scene}(b), roots hide a dirt track from the UGV. The aerial view in Fig.~\ref{fig:scene}(c) shows~where~it~bends.

To use that view, the UGV must locate the track relative to its wheels. A global navigation satellite system (GNSS) can give both robots a common reference for time and position. For example, V2U4Real uses Global Positioning System (GPS) time to synchronize sensors and real-time kinematic (RTK) positions for initial alignment~\cite{v2u4real}. However, under tree cover, a survey-grade receiver with network corrections obtained no fixed solution in 30~s at any test site. Its horizontal root-mean-square error reached 2.03~m~\cite{forestfix}.
\SceneFigure

Without GNSS, the robots lose this shared reference. Their clocks can drift apart, and relative position errors can shift the track on the map. Aerial scans and reports of the distance between the robots must also share a radio link with limited bandwidth. We study air--ground cooperative perception under these constraints.

\emph{Communication bandwidth.} Peterson \emph{et al.} report that their two RTK-equipped robots shared about 100~Mb/s for data and commands~\cite{peterson}. In GNSS-denied underground trials, Saboia \emph{et al.} measured peak rates of 12.4--20.3~Mb/s from robots to the base station. Their robots could pause exploration to transmit queued data~\cite{achord}. With the full link available, a 3~MB scan would take 0.24~s at 100~Mb/s and 1.5~s at a measured UAV downlink rate of 2~MB/s (16~Mb/s)~\cite{papicRescue}. If the last separation report expires during transmission, our UGV commands zero speed.

\emph{Time calibration.} A timing offset between a robot's camera and its odometry can bias the attitude used during a turn~\cite{qin_time,versavis}. A clock offset between robots affects the estimated~age~of~feedback~\cite{ntp}.

\emph{Relative translation.} Errors in relative position can reach several decimeters~\cite{lu_air}. If the UGV places the aerial scan too low, the same patch of soil appears at two heights. The UGV may mistake level ground for a step.

Our contribution is a cooperative perception method that uses one aerial semantic point cloud for registration and traversability mapping. The UAV sends each valid scan in full. To save bandwidth, the UGV derives registration features from the same coordinates it uses for mapping. Both robots reduce the age limit for feedback by the maximum clock offset. To reduce sensitivity to camera--odometry timing errors, the UGV estimates the rotation between exposures by matching shared surfaces. It then uses the displacement residual from that match to correct relative translation errors before fitting the ground. Each point carries its class probabilities through both corrections.
\OverviewFigure

With the same planner in two simulated environments, the UGV finished \SoloCompletions/\SoloAttempts{} drives alone and \TeamCompletions/\TeamAttempts{} with both views. Mean scored time fell by \SavedRate{} and \RidgeRate{}.

\section{Related Work}
\emph{Off-road traversability.} RoadRunner M\&M estimates elevation and traversability from cameras and light detection and ranging (LiDAR)~\cite{roadrunner}. Tremblay \emph{et al.} predict connections between traversable locations~\cite{tremblay}. Class probabilities inform path evaluation~\cite{han_hppc}, and RSPMP combines image predictions with LiDAR to map traversal costs~\cite{chen_rspmp}. In tall vegetation, aerial images help predict vehicle vibration~\cite{fortin}.

\emph{Maps and aerial observations.} Nishiwaki \emph{et al.} use a prior orchard map for localization and terrain costs~\cite{nishiwaki_orchard}. Delmerico \emph{et al.} balance aerial exploration against UGV travel time~\cite{delmerico}. PACE and ColAG schedule aerial observations~\cite{pace,colag}. Samineni \emph{et al.} use candidate trajectories to decide when to request a map update~\cite{samineni}. We build a local traversability map online from both views.

\emph{Communication bandwidth.} Zhang \emph{et al.} assume a reliable low-latency link to detect drivable areas~\cite{zhang_da}. Where2comm selects features by spatial confidence for collaborative detection~\cite{where}. Suthar and Maity send occupancy values and coordinates near the ground robot's path~\cite{suthar}. We derive registration features from the same coordinates used to map terrain, leaving more time for feedback on the shared link.

\emph{Time calibration.} Fortin \emph{et al.} aligned video and ground measurements at the onset of motion~\cite{fortin}. V2U4Real uses GPS time and hardware triggers~\cite{v2u4real}. Qin and Shen estimate the camera--inertial offset online~\cite{qin_time}. We match surfaces across independently timed scans to estimate the \mbox{rotation between exposures}.

\emph{Relative translation.} Forster \emph{et al.} align aerial reconstructions with ground depth measurements~\cite{forster}. Yue \emph{et al.} merge maps in GNSS-denied environments~\cite{yue}, and CoAlign corrects poses with shared detections~\cite{coalign}. Pose uncertainty affects height estimates~\cite{fankhauser} and route choice~\cite{sharma}. With accurate gravity, Lu \emph{et al.} found that halving the transmitted keypoints from 1,024 to 512 increased translation error from 0.065 to 0.209~m on their first dataset~\cite{lu_air}. We use the displacement residual from registration to bring both scans into alignment before fitting a common ground surface.

\section{Mapping Traversability from Two Views}
\ConstraintFigure
In Fig.~\ref{fig:overview}, both robots see the rock, but only the UAV sees the ground beyond it. The UGV aligns the scans at the rock, then uses both views to estimate ground height and identify obstacles. The UGV assigns each cell a traversal cost or marks it as blocked. A* searches this local map for a path toward the next stop.

\subsection{One Semantic Point Cloud}
Each robot records a camera image and a LiDAR scan. For each return we store a pair $(\mathbf p,\boldsymbol\pi)$, where $\mathbf p$ is the 3D position in the robot's frame at exposure and $\boldsymbol\pi$ gives probabilities for 24 classes. A rigid transform $(\mathbf R,\mathbf t)$ acts on the pair as
\[
 (\mathbf p,\boldsymbol\pi)\;\longmapsto\;
 (\mathbf R\mathbf p+\mathbf t,\boldsymbol\pi).
\]
The UGV estimates the transform from gravity and shared surfaces. A patch of soil behind the rock receives the same correction as the rock. Its class probabilities stay with it as it moves across cell boundaries.

\emph{Predicting material.} A frozen DINOv3 ViT-B/16 encoder~\cite{dino} maps a $752\times480$ image to a $47\times30$ feature grid. We sample image features for LiDAR returns that project into the image and lie at most 0.20~m behind the nearest return at that pixel. We project 768 features to 128 and zero the image input for invisible returns.

A PointPillars-style encoder~\cite{pillars} pools returns in 0.5~m pillars to produce 64 geometric features per point. This lets the UAV classify points outside its camera view. Each robot has its own multilayer perceptron (MLP) with hidden layers of width 128 and 64. It takes the two feature vectors, a visibility flag and eight auxiliary inputs including range and acquisition time relative to exposure.

\emph{Pairing observations.} The two cameras trigger independently. At exposure $t_g$, the UGV stores its scan and map pose and sends a scan identifier. The UAV includes this identifier with its observation at $t_a$. The UGV retrieves the scan and pose at $t_g$ even if it has since turned.

Let $\mathbf t_{ga}$ be the UAV origin at $t_a$ expressed in the UGV frame at $t_g$. Our input is a measured displacement $\hat{\mathbf t}_{ga}$ satisfying $\|\hat{\mathbf t}_{ga}-\mathbf t_{ga}\|_2\le e$. A relative measurement taken at one instant must be propagated across the exposure gap using local motion. The UGV estimates the rotation $\mathbf R_{ga}$ from the UAV axes at $t_a$ to the UGV axes at $t_g$.

\subsection{Transmitting the Semantic Point Cloud}
\label{sec:transmission}
\emph{Requesting a scan.} The UAV requests a UGV reference scan before capturing its own. The sender starts a 2~s timer when it takes the request. The UAV waits until the timer expires, the sender is idle and no request is pending. The schedule is independent of terrain and vehicle motion.

The UAV checks for an advancing timestamp, a local scan age of $-0.02$ to 1.5~s, a valid image and at least 64 returns.

\emph{Encoding the scan.} The UAV keeps all three coordinates at 32 bits each. Quantizing the 24 class probabilities from 32 to 8 bits each reduces the size of a return from 108 to 36 bytes before compression.

The packet includes calibration, timing and scan identifiers. Registration adds only a format tag and the gravity direction. The UAV compresses the arrays with Zstandard and transmits the packet if it fits the byte budget.

\emph{Reusing point coordinates.} The UGV derives registration features from the coordinates it already receives for mapping. It estimates local surface orientations from neighboring points in a downsampled copy of the aerial scan. The UGV uses these features to align the scans (Section~\mbox{\ref{sec:registration}}) and applies the resulting transform to every aerial point, preserving its class probabilities.

Compared with \emph{Full scan + features}, our method retains the full semantic point cloud and omits the separate arrays of sampled coordinates, class probabilities and surface normals.

\subsection{Surface Registration}
\label{sec:registration}
\emph{Which rotation is needed?} Let $\mathbf R_i(t)$ map the body axes of robot $i$ to common axes, and let $\epsilon_i$ be the time of its attitude query minus its exposure time. The odometry estimate is
\begin{equation}
 \mathbf R_{\mathrm{odo}} =
 \mathbf R_g(t_g+\epsilon_g)^\top \mathbf R_a(t_a+\epsilon_a).
 \label{eq:odom}
\end{equation}
With exact attitudes and $\epsilon_g=\epsilon_a=0$, this expression gives the correct rotation even when $t_g\ne t_a$. The error arises when a robot turns between its attitude query and its own exposure.

Equal query offsets can still give different errors on the two robots. For planar motion with a common offset $\epsilon$, the yaw error is approximately $(\dot\psi_a-\dot\psi_g)\epsilon$, where $\dot\psi_i$ denotes yaw rate at exposure. For example, a rate difference of $50^\circ$/s over 20~ms gives a $1^\circ$ error. At 20~m range the point moves by 0.35~m, more than one planning cell.

\emph{Heading search.} To estimate rotation directly from the scans, we express each UGV point relative to the measured UAV origin, $\mathbf q_i=\mathbf p_{g,i}-\hat{\mathbf t}_{ga}$. We restrict the aerial search to a radius of $\max_i\|\mathbf q_i\|_2+e+0.70$~m. This covers the ground scan, the displacement uncertainty and the initial matching radius. The restriction applies only to registration.

We require at least 120 points per cloud after downsampling on a 0.12~m voxel grid. Fitting a plane to each point's 12 nearest neighbors gives its normal. Aligning the measured gravity directions leaves only yaw (Fig.~\ref{fig:constraints}(b)). For a ground-to-air rotation $\mathbf Q_\psi$, $d_i(\psi)$ is the distance from $\mathbf Q_\psi\mathbf q_i$ to the nearest aerial point. The heading score is
\begin{equation}
 S(\psi)=\frac{\sum_i w_i[1-(d_i(\psi)/r)^2]_+}{\sum_i w_i},
 \quad w_i=1.15-(\mathbf n_i^\top\mathbf d_g)^2 ,
 \label{eq:yaw}
\end{equation}
where $[x]_+=\max(x,0)$, $r=0.75$~m, $\mathbf n_i$ is the ground scan normal and $\mathbf d_g$ is the unit down vector in UGV axes. The cutoff limits the influence of surfaces seen by only one robot. A sample with its nearest neighbor at $r/2$ contributes $0.75w_i$ to the numerator. At distance $r$ or beyond, it contributes zero but its weight remains in the denominator.

A flat patch can match at many headings. Its normal is parallel to gravity, so its weight is 0.15. A vertical face receives weight 1.15 even if the robots disagree on its class. We sample up to 900 points at evenly spaced indices and evaluate~\eqref{eq:yaw} every $6^\circ$ over a full turn. We refine the three highest local maxima, or fewer if available, by testing offsets of $\pm1.5^\circ$ and $\pm3^\circ$.

\emph{Refining the pose.} A timing error can tilt the measured gravity direction. We let generalized iterative closest point (GICP)~\cite{gicp,smallgicp} adjust yaw, pitch and roll. A temporary translation lets the fit account for displacement error without forcing a change in rotation. We run up to 24 iterations at each radius, 0.70~m then 0.20~m.

\emph{Checking the fit.} We count nearest neighbors within 0.32~m as inliers if the absolute dot product $c$ of their aligned normals exceeds 0.65. For aerial normal $\mathbf n$ and unit down vector $\mathbf d_a$, let $s=1-(\mathbf n^\top\mathbf d_a)^2$. We require convergence and at least 120 inliers covering at least 15\% of ground samples. At least 60 inliers must have $s>0.30$.

Many inliers on a single plane still leave motion along that plane poorly constrained. We check the six directions of motion using the point-to-plane Jacobian. Each row is $[(\mathbf x\times\mathbf n)^\top,\mathbf n^\top]$, with $\mathbf x$ the centered, scaled position of a transformed inlier. We divide centered positions by the larger of 1~m and their root mean square coordinate. We require the ratio of the smallest to the largest eigenvalue of the normal matrix to be at least $10^{-4}$.

We discard fits with a median absolute plane residual above 0.065~m, tilt correction above $8^\circ$ or translation adjustment above $e+0.12$~m. The last test allows one voxel beyond the measurement bound during fitting. If the first seed passes, we skip seeds whose initial heading scores fall below 80\% of the top score.

We rank the remaining fits by summing $(0.15+s)c^2/[1+(u/0.05)^2]$ over inliers and dividing by the ground sample count, with plane residual $u$ in meters. Repeated tree trunks can support several alignments. We reject a scan if no fit passes or if another valid rotation over $4^\circ$ from the best scores at least 88\% as high.

\emph{Placing the scan.} The search maps UGV points into the UAV frame by $\mathbf q\mapsto\mathbf Q\mathbf q+\mathbf b$. Mapping needs the inverse. Solving for the original UGV coordinates gives
\[
 \mathbf p_g \simeq \mathbf Q^\top\mathbf p_a+
 \hat{\mathbf t}_{ga}-\mathbf Q^\top\mathbf b .
\]
We keep the fitted rotation $\widehat{\mathbf R}_{ga}=\mathbf Q^\top$ and the residual displacement $\mathbf d=-\mathbf Q^\top\mathbf b$ separately. The UGV first uses its pose at $t_g$ and the measured translation to place the~point~in~map~coordinates,
\begin{equation}
 \mathbf p_w=\mathbf R_g(t_g)
   (\widehat{\mathbf R}_{ga}\mathbf p_a+\hat{\mathbf t}_{ga})+\mathbf t_g(t_g).
 \label{eq:placement}
\end{equation}
Escort guidance uses this measured translation throughout. Only the terrain map uses the residual correction.

\emph{Escort feedback.} The UGV sends its pose and waits for the UAV to report horizontal separation and forward displacement. The target interval between exchanges is 0.2~s. With clock disagreement bounded by $\delta$, the robots accept messages of apparent age $a$ only if $-\delta\le a\le1.2\,\mathrm{s}-\delta$. The actual age then stays within 1.2~s.

Missing or expired feedback triggers a zero-speed command, as does a separation of at least 7~m. A trailing UAV can also limit UGV speed. The UAV aims 0.5--2~m ahead, shortening its lead on turns. It uses the full LiDAR scan to avoid obstacles at up to 4.5~m/s.

\subsection{Online Traversability Mapping}
\emph{Correcting translation.} If two views of level soil differ in height by 0.20~m, each point can lie within one grid width of its true position. Lowering the fitted ground by that amount can push returns already 0.07~m above it past the 0.25~m step threshold. We correct the displacement before estimating ground height (Fig.~\ref{fig:constraints}(c)).

We rotate $\mathbf d$ from UGV to map axes and limit its length to the measurement bound $e$. Every point in the aerial scan receives the same shift,
\begin{equation}
 \mathbf p'_w=\mathbf p_w+\mathbf R_g(t_g)\mathbf d
              \frac{e}{\max(e,\|\mathbf d\|_2)},\quad e>0.
 \label{eq:shift}
\end{equation}
A fit can thus pass the registration checks with a residual larger than $e$, yet move the mapped points by at most $e$. We remove returns classified as the UGV inside its estimated body volume expanded by $e$.

\emph{Matching surfaces.} The UGV starts each drive with an empty terrain map. It keeps a history of its own observations and adds the latest accepted aerial scan if it is at most 3~s old. Aerial points never enter the ground history, so rebuilding the map cannot count them twice. The controller can reuse a map for up to 2~s.

For each UGV point $i$, we select up to four nearest aerial points less than 0.20~m away and discard those with a height difference above 0.09~m. The height test separates nearby surfaces at different elevations. We mix a prediction of age $a$ seconds with a uniform distribution to obtain $\bar{\boldsymbol\pi}$. The observation retains weight $2^{-a/10}$.

For a nonempty set $N_i$ of matches at distances $d_{ij}$ in meters, we combine the two views at the UGV point,
\begin{equation}
 \boldsymbol\pi_i^* =
 \tfrac12\bar{\boldsymbol\pi}_{g,i}+
 \tfrac12\frac{\sum_{j\in N_i}w_{ij}\bar{\boldsymbol\pi}_{a,j}}
 {\sum_{j\in N_i}w_{ij}},\quad
 w_{ij}=\left(1-\frac{d_{ij}}{0.20}\right)^2 .
 \label{eq:vote}
\end{equation}
Normalizing within the aerial view gives both robots equal weight. If four aerial points lie at the same distance, each receives one eighth of the weight and the UGV point retains one half. This keeps a dense aerial scan from dominating a single match. Several UGV points can share a neighbor.

We suppress duplicate aerial returns within 0.10~m of a match. We retain a rigid aerial return if the UGV classifies its counterpart as nonrigid. Unmatched points keep their coordinates and class distributions, including the terrain seen only from the air.

\emph{Estimating ground height.} We fit a single terrain surface to the resulting point cloud. We take the lowest return in each 0.5~m cell and use a morphological opening to screen out elevated patches. At each planning cell we fit a plane to at most 16 nearby ground samples within 1.5~m. We refit twice, excluding residuals above 0.15~m. We require at least six samples spread in two dimensions and a weighted root mean square residual at most 0.12~m.

\emph{From material to cost.} The fitted plane tells us which points are near the ground. Their class probabilities tell us how costly that ground is to cross. Let $G$ contain the returns in a 0.25~m cell from 0.15~m below to 0.25~m above the plane. For $|G|>0$ the initial cell cost is
\begin{equation}
 C(G)=1+\frac{1}{|G|}\sum_{i\in G}\mathbf c^\top\boldsymbol\pi_i^* ,
 \label{eq:cost}
\end{equation}
where $\mathbf c$ lists class costs and an unmatched point keeps its own age-adjusted distribution. For example, soil, grass and rock carry costs of 0.10, 0.35 and 3.00. A patch seen only from the air can thus affect the path before the UGV sees it.

Unobserved cells start at cost 4. We add twice the local grade and block grades above 0.70. Height and the most likely class also determine obstacle candidates. For example, a trunk can count as a candidate above 0.12~m, while grass at that height contributes to the ground cost. Two candidates in a cell or one at least 0.50~m high suffice to mark an obstacle. Unconfirmed candidates raise the cost to at least 6.

\subsection{Using the Map for Path Selection}
The stops are given in order. A* searches the 50~m square map with 0.55~m clearance. When the stop lies outside the map, we find the four-connected region of finite cost reachable from the UGV. We exclude its footprint and select the cell center closest to the stop, requiring at least 0.75~m of progress. A new aerial observation can change which side of an obstacle leads to this local goal.

For a stop inside the map, we check for shortcuts if the path exceeds the direct distance by at least 2.5~m and 15\%. We try the stop itself and rejoin points over 3~m away at 40, 55, 70 and 85\% of the remaining path length. The wheels need ground support 0.28~m to either side of the centerline at a grade of at most 0.22. Below 0.80~m clearance we also require UGV measurements under the chassis. We limit narrow sections to 2~m each and 25\% of the path in total.

We estimate travel time as $L/v_{\max}+|\alpha|/\omega_{\max}$ for remaining length $L$ and initial turn $\alpha$ toward a point up to 3~m along the path. We use 5~m/s and 0.6~rad/s. The original path must be at least 1.15 times as long as the shortcut. We choose the fastest candidate that saves at least 1.5~s and 2.5~m, maintains clearance and increases integrated cost by at most 10\%.

\section{Experiments}
\label{sec:experiments}
\subsection{Simulation and Perception Inputs}
We drove three fixed routes in each of two woodlands, \emph{Rural Australia}~\cite{rural} and \emph{RidgeForest}, with Unreal Engine 5.2 and an NVIDIA RTX 5080. The UGV used camera-visible returns from a 32-channel LiDAR ($90^\circ$ forward, 50~m range). The UAV used a 128-channel LiDAR ($360^\circ$, 80~m). Both settings in Table~\ref{tab:conditions} used independent exposures. In each case the UGV estimated relative rotation by matching surfaces across the two scans.
\begin{table}[t]
\caption{Shared link and simulated input errors}
\label{tab:conditions}
\centering\small
\setlength{\tabcolsep}{3pt}
\begin{tabular*}{\linewidth}{@{\extracolsep{\fill}}lcc@{}}
\toprule
Parameter & Constrained & Unconstrained \\
\midrule
Shared link capacity & $2$~MB/s & Unlimited \\
Attitude query offset & $-20$~ms & $0$~ms \\
UAV clock offset & $-5$ to $-3$~ms & $0$~ms \\
Translation input error & $0.18$--$0.20$~m & $0$~m \\
\bottomrule
\end{tabular*}

\par\smallskip\begin{minipage}{\linewidth}\footnotesize
In both settings the cameras trigger independently. The UGV estimates rotation from scans and corrects translation. Each query offset refers to the local exposure time.
\end{minipage}
\end{table}
\begin{table*}[t]
\caption{Scored time and completion on three routes in each simulated woodland}
\label{tab:missions}
\centering\small
\setlength{\tabcolsep}{2.4pt}
\begin{tabular*}{\linewidth}{@{\extracolsep{\fill}}lcccc@{}}
\toprule
\emph{Rural Australia} & Easy & Moderate & Difficult & All routes \\
\midrule
Ground only & 73.25 $\pm$ 4.24 (6/6) & 154.71 $\pm$ 45.57 (5/6) & 174.42 $\pm$ 55.96 (5/6) & 134.13 $\pm$ 59.73 (16/18) \\
Path VoI (adapted)~\cite{suthar} & 72.46 $\pm$ 5.90 (6/6) & 71.73 $\pm$ 26.00 (6/6) & 94.27 $\pm$ 24.49 (6/6) & 79.49 $\pm$ 22.39 (18/18) \\
Where2comm (adapted)~\cite{where} & 67.11 $\pm$ 3.85 (6/6) & 85.51 $\pm$ 59.65 (6/6) & 100.15 $\pm$ 15.87 (6/6) & 84.26 $\pm$ 36.31 (18/18) \\
\textbf{Proposed} & 65.18 $\pm$ 5.74 (6/6) & 51.78 $\pm$ 5.31 (6/6) & 90.08 $\pm$ 15.28 (6/6) & 69.01 $\pm$ 18.80 (18/18) \\
Unconstrained (reference) & \textbf{61.68} $\pm$ 4.01 (6/6) & \textbf{50.37} $\pm$ 9.35 (6/6) & \textbf{89.30} $\pm$ 24.80 (6/6) & \textbf{67.12} $\pm$ 22.23 (18/18) \\
\midrule
\emph{RidgeForest} & Slope & Pass & Gully & All routes \\
\midrule
Ground only & 44.84 $\pm$ 3.32 (6/6) & \textbf{30.29} $\pm$ 0.93 (6/6) & 148.43 $\pm$ 100.31 (3/6) & 74.52 $\pm$ 76.76 (15/18) \\
\textbf{Proposed} & \textbf{43.18} $\pm$ 2.02 (6/6) & 34.42 $\pm$ 3.23 (6/6) & \textbf{47.48} $\pm$ 3.99 (6/6) & \textbf{41.69} $\pm$ 6.34 (18/18) \\
\bottomrule
\end{tabular*}

\par\smallskip\begin{minipage}{\linewidth}\footnotesize
Mean time (s) $\pm$ sample standard deviation (finished/attempted). Bold marks the lowest mean per column in each scene. Failures cost 240~s. All teams use 2~MB/s except the unconstrained reference. The adaptations use our registration and UGV controller. Trials span multiple batches.\BookletSources
\end{minipage}
\end{table*}
\RouteFigure

\emph{Positioning inputs.} The UGV started with an ordered list of stops and an empty terrain map. The simulator supplied each robot's local motion, the UGV pose at exposure and the relative displacement between the two exposures. The UGV required this displacement from the first scan pair onward. We perturbed it before registration in the constrained setting.

We trained the classifiers on labeled camera-visible returns from 791 frame pairs in three recordings. On 233 pairs from a fourth recording, accuracy on labeled returns was 81.21\% for the UGV and 78.67\% for the UAV. The UAV also uses LiDAR outside this view. The three Rural Australia routes share the training scene. On Easy, 17 of the 791 training positions lie within 1~m of a sampled UGV position in Fig.~\ref{fig:routes}. None do on Moderate or Difficult.

RidgeForest has a different terrain and obstacle layout. No training or validation position lies inside its boundaries. The scenes share assets, vehicles and physics. We kept the classifiers and navigation settings fixed.

\emph{Link capacity.} Both directions share a serial link. A scan blocks feedback until transmission ends. At 2~MB/s (16~Mb/s), 2.4~MB fills the 1.2~s feedback window. This threshold lies between the typical sizes of full scans with and without separate features. A proposed UAV--UGV relay includes this rate~\cite[Fig.~1]{bluemmRelay}. Papi\'c \emph{et al.} measured 2~MB/s on a 2.59~km UAV image downlink~\cite[Table~5]{papicRescue}. The sender has a separate 3~MB/s budget with an 11~MB burst allowance.

\emph{Timing.} The median gap between exposures was \GapMS~ms across the \MainPackets{} scans received with our method in Rural Australia. To model camera--odometry timing errors~\cite{versavis,huai_mobile}, we queried attitude and gravity 20~ms before each robot's own exposure. LiDAR motion compensation and the stored UGV pose retained their original timestamps.

For escort messages we varied the UAV clock lag sinusoidally from 3 to 5~ms over a 60~s cycle, within the 1--5~ms range reported for device--server clock errors~\cite[Sec.~3.4]{ntp}. We set $\delta=5$~ms for the feedback age check. The local offset affects~\eqref{eq:odom} and both gravity directions.

\emph{Displacement.} The 0.209~m error reported by Lu \emph{et~al.}~\cite[Table~II]{lu_air} motivates the scale of our test. We set $e=0.20$~m in simulation and sampled errors near that bound, uniformly by volume in a spherical shell of radii 0.18 and 0.20~m. All points in one scan shared the error. The \MainPackets{} scans received with our method in Rural Australia had \UniqueIds{} distinct identifiers. Repeating an identifier reproduced the same perturbation across drives.

The unconstrained reference removed the link limit, timing offsets and displacement error. It kept the same $e=0.20$~m bound. Despite the exact input, the UGV applied a translation correction to all \ReferenceAccepted{} accepted scans.

\subsection{Evaluation Protocol}
We restarted the simulator for each of six drives per route and method. The UGV had to visit each goal in order and obey a 5~m/s speed limit. Arrival was the first entry within 1~m of the goal in the horizontal plane, with no dwell requirement. We measured wall time from the first control command to arrival at the final goal. A timeout, disallowed collision or horizontal separation above 8~m scored 240~s. We assigned the remaining time to the unfinished leg and zero to later legs. We express the reduction in mean time as a percentage of the ground-only mean.

Table~\ref{tab:missions} covers 126 drives and Table~\ref{tab:ablation} covers 90 in Rural Australia. They share the 18 drives with our constrained method in that scene, giving 198 distinct drives. We repeated two interrupted runs with the same starts and goals, one after a LiDAR outage in row 4 of Table~\ref{tab:ablation} and one after a process stopped on Gully. All driving failures counted.
\begin{table*}[t]
\caption{Full scans in Rural Australia with timing and translation errors at 2~MB/s}
\label{tab:ablation}
\centering\small
\setlength{\tabcolsep}{3pt}
\begin{tabular*}{\linewidth}{@{\extracolsep{\fill}}lcllrrrrrc@{}}
\toprule
& \multicolumn{3}{c}{Full scan in every row} & \multicolumn{3}{c}{Route means (s)} & \multicolumn{3}{c}{All routes} \\
\cmidrule(lr){2-4}\cmidrule(lr){5-7}\cmidrule(lr){8-10}
Row & Extra features & Rotation & Translation & Easy & Moderate & Difficult & Mean (s) & $\Delta$ from 1 (s) [95\% CI] & Finished \\
\midrule
\textbf{1 (ours)} & No & Surface fit & Corrected & 65.18 & 51.78 & 90.08 & 69.01 & --- & 18/18 \\
2 & Yes & Surface fit & Corrected & 80.39 & 68.61 & 129.81 & 92.94 & +23.92 [13.22, 36.96] & 18/18 \\
3 & No & Surface fit & Measured & 94.87 & 89.57 & 164.72 & 116.38 & +47.37 [32.31, 64.13] & 16/18 \\
4 & No & Odometry & Measured & 109.82 & 84.95 & 168.57 & 121.11 & +52.10 [39.23, 66.00] & 17/18 \\
5 & Yes & Odometry & Measured & 113.85 & 133.56 & 170.47 & 139.29 & +70.28 [54.92, 88.25] & 17/18 \\
\bottomrule
\end{tabular*}

\par\smallskip\begin{minipage}{\linewidth}\footnotesize
Six drives per route. Row 2 adds features while the UGV still computes normals. Compare rows 1 and 3 for translation and 3 and 4 for rotation \mbox{(Section~\AblationSection)}. Intervals use unrounded means and resampling within routes. Timeouts count as 240~s.
\end{minipage}
\end{table*}

We ran the methods in separate batches except for the unconstrained reference and rows 3 and 4 of Table~\ref{tab:ablation}, which we interleaved. We resampled six drives with replacement independently for each route and method. We report the 2.5th and 97.5th percentiles of 20,000 differences in mean score, weighting routes equally. These 95\% bootstrap intervals capture repeat variation on fixed routes and exclude systematic differences between batches or scenes.

We interpolated UAV positions at UGV control times to check the 8~m separation limit. Peak horizontal separation was \MaxSeparation~m in Rural Australia and \RidgePeak~m in RidgeForest. No disallowed rigid contacts occurred in Rural Australia.

\subsection{Navigation Time and Completion}
Cooperative perception reduced mean driving time on each route in Rural Australia (Table~\ref{tab:missions}). With its own sensors alone, the UGV finished 16/18 drives and averaged \SoloFinished~s on those 16 or \SoloTime~s with timeouts. With our method at 2~MB/s, it finished all 18 in \TeamTime~s on average, saving \GroundDelta~s (95\% interval \GroundLower{} to \GroundUpper~s). Time differences were largest where the paths diverged (Fig.~\ref{fig:routes}).

\emph{Where did the UGV save time?} On Easy (Fig.~\ref{fig:routes}(a)), the two policies followed similar paths. Mean distance fell from \SoloEDist{} to \TeamEDist~m and mean time fell by \EasySaved~s. On Moderate (Fig.~\ref{fig:routes}(b)), the first stop was only 13.5~m from the start. One solo drive covered 122~m without reaching it. Including that timeout, mean time to this stop fell from \SoloMOne{} to \TeamMOne~s with the aerial observations.

Even among completed drives on Moderate, the UGV traveled \SoloMDist~m alone and \TeamMDist~m with the UAV on average. On Difficult (Fig.~\ref{fig:routes}(c)), the difference came later. One solo drive timed out between stops 1 and 2. That leg accounted for \SecondSaving~s of the \DifficultSaved~s saved on the route. On completed drives the UGV traveled \SoloDDist~m alone and \TeamDDist~m with aerial observations, on average.

\emph{What should the UAV send?} To compare selection policies at the same link rate, we adapted two methods to the woodland task. Both use our registration and UGV controller. Terrain changes, motion and periodic refreshes trigger updates. For each update they reserve points for alignment, then fill the remaining budget with ranked columns of terrain. Each update carries at most 65,536 returns. All can support registration, but only selected terrain enters the map.

Path VoI~\cite{suthar} ranks changes in occupancy by their value of information near the planned path. The UAV also moves toward unexplored waypoints. Our Where2comm adaptation~\cite{where} uses the UGV's uncertainty to request terrain and weights these requests by aerial semantic confidence. It fuses aligned class probabilities by attention in shared voxels.

Both adaptations finished 18/18 drives. Path VoI averaged \PathVoITime~s and Where2comm \WherePortTime~s. Both took longer than our method (\TeamTime~s) despite lower two-way traffic per drive (\PathVoITraffic{} and \WherePortTraffic~MB versus \TeamTraffic~MB). In one Where2comm run on Moderate, reaching the first stop alone took \WhereFirst~s. These times also reflect the change in flight paths for Path VoI and in fusion for Where2comm.

\emph{Removing the constraints.} The reference finished \UnconstrainedDone{} drives in \UnconstrainedTime~s on average. The mean difference was $\ReferenceDelta$~s. The 95\% interval ($\ReferenceLower$ to $\ReferenceUpper$~s) included zero.

\emph{RidgeForest.} On the three routes in the second woodland, the UGV finished \RidgeSoloDone{} drives alone and \RidgeTeamDone{} with both views. Mean scored time fell from \RidgeSolo{} to \RidgeTeam~s, a saving of \RidgeRate{} (\RidgeDelta~s, 95\% interval \RidgeLower{} to \RidgeUpper~s). The batches ran four days apart. Resampling pairs matched by route and repetition gave a similar interval (\RidgePairLow{} to \RidgePairHigh~s).

On Gully the UGV alone hit the same tree in three drives. Its map marked the contact cell as blocked about 1~s before each impact. The cause remains unclear. The team finished all six drives. The three pairs with collisions accounted for \RidgeFailed~s of the \RidgeDelta~s saved overall. In the 15 pairs where both finished, the team saved \RidgeCommon~s on average. Scoring each collision at 60~s reduced the overall saving to \RidgeShort~s.

The team was faster in four of six runs on Slope and slower in all six on Pass. Without Gully, the UGV alone saved \GullyExcluded~s per drive.

\subsection{Ablation Study}
\label{sec:ablation}
The UGV needs a timely scan, accurate point positions and a map that preserves traversable ground. Fig.~\ref{fig:constraints} tests each requirement on fixed inputs. Table~\ref{tab:ablation} reports separate drives with all three constraints in force. A different path can change later observations. Row 1 repeats our constrained drives from Table~\ref{tab:missions}.

\emph{Can the scan arrive in time?} We encoded the same 34 scans with and without separate registration features (Fig.~\ref{fig:constraints}(a)). We held quantization and compression fixed. The decoded coordinates and class probabilities were identical in every pair. Omitting the extra features reduced traffic from \ExplicitVolume~MB to \DerivedVolume~MB, saving \ByteChange~MB (\ByteSaving{}).

In independent drives (rows 1 and 2), the UGV computed normals from the full scan. Its solver ignored the extra features sent in row 2 (\ExtraFeatureMB~MB per scan on average).

The mean packet size rose from \TeamPacketMB~MB in row 1 to \ExtraPacketMB~MB in row 2. The \MainPackets{} scans received in row 1 occupied the link for \ShortestPacket--\LongestPacket~s each. All \ExtraReceived{} in row 2 took \ShortestExtra--\LongestExtra~s, longer than the feedback lifetime. For the \UsedPackets{} and \ExtraUsed{} scans used by the controller, respectively, median time from exposure to first use rose from \TeamFirstAge{} to \ExtraFirstAge~s.

While awaiting feedback, the UGV commanded zero speed for \TeamWait~s per drive in row 1 and \SeparateWait~s in row 2. The wheels could still move during these commands. Routes and turns also changed. Row 2 took \SeparateDelta~s longer per drive on average (95\% interval \SeparateLower{} to \SeparateUpper~s).

\emph{Can the UGV recover rotation?} We compared odometry and registration on all \MainPackets{} scans received in row 1, keeping the measured translation fixed (Fig.~\ref{fig:constraints}(b)).

We sampled up to 512 evenly spaced returns per scan and excluded predicted vehicle points. The simulator's UAV pose at exposure gave the reference positions. We scored both methods on the same \MainPoints{} points. Registration returned no rotation for three scans, so their points counted as misses for registration. The fraction of points within 0.25~m of their reference positions rose from \MainOdomRate{} with odometry to \MainFitRate{} with registration.

Did registration also improve placement along the UGV's path? For each of the \UsedPackets{} scans used for control, we traced up to 12~m of recorded travel from the moment the controller first used that scan. We grouped points by the horizontal distance from their reference positions to this path segment. Of the \NearSamples{} points within 1~m of the path, \NearDirectRate{} met the tolerance with odometry and \NearFitRate{} with registration. For the \FarSamples{} points farther away, the corresponding rates were \FarDirectRate{} and \FarFitRate{}.

To isolate rotation error, we kept both rotation estimates and all acceptance decisions fixed. We replaced the measured translation in~\eqref{eq:placement} with the exact displacement between the two exposure positions in simulation. On the same \MainPoints{} points, \ExactOdomRate{} fell within 0.25~m with odometry and~\ExactFitRate{}~with~registration.

Could the gap between exposures alone explain the odometry errors? With exact attitudes at the two exposure times,~\eqref{eq:odom} leaves only the displacement error of at most 0.20~m, within the 0.25~m tolerance.

In separate drives, the UGV averaged \DirectTime~s with odometry (row 4) and \RawTime~s with registration (row 3). The mean saving was \RotationDelta~s, but the 95\% interval ($\RotationLower$ to $\RotationUpper$~s) included zero.

\emph{Why correct translation as well?} Even the largest displacement error we impose, 0.20~m, is below the 0.25~m tolerance. Points can fall within this tolerance yet fail the 0.09~m height test for fusion. For the \AcceptedScans{} scans with an accepted rotation, we held that rotation fixed and compared~\eqref{eq:placement} with~\eqref{eq:shift}. Across \AcceptedPoints{} points, mean 3D error fell from \BeforeShiftCM{} to \AfterShiftCM~cm.

We replayed six recorded route starts in Rural Australia to see how the shift affected the terrain map. Each recording lasted 32~s. After the first accepted aerial scan we sampled every twelfth map and the last. We fixed the scans, class predictions, vehicle pose, goal, rotation and fusion weights for each query. For a reference map we used the exact displacement between the two simulated exposures.

A path can still exist when part of a track is blocked. We therefore measured \emph{extra blockage}, the fraction of observed ground cells open on the reference map that received infinite cost on the test map. We excluded the UGV footprint and required 0.55~m clearance on both maps. The reference retains classification and rotation errors, so it cannot establish which cells are safe to cross.

Across \ReplayQueries{} queries and \ReplayCells{} eligible cells, correcting translation reduced extra blockage from \BeforeBlocked{} to \AfterBlocked{} (Fig.~\ref{fig:constraints}(c)). Each cell counted once per query. Over all \ReplayUpdates{} updates the rates were \BeforeAllBlocked{} and \AfterAllBlocked{}. Of the \ClosedCells{} observed cells blocked on the reference map, the test map opened \BeforeOpened{} before correction and \AfterOpened{} afterward.

The direction of the shift matters for terrain fitting. Removing only vertical error left \VerticalOnly{} of eligible cells blocked. Removing only horizontal error left \HorizontalOnly{}. A lower aerial surface can make UGV ground returns appear elevated. We traced cells where at least two such returns crossed the 0.25~m step threshold with their positions and predicted ground classes fixed. Among cells blocked only on the test map, \BeforeSteps{} met this criterion before correction and \AfterSteps{} afterward.

For \BothPlans{} queries both test maps yielded a path. Correction reduced the number of queries with extra blockage on the reference path from \BeforeCut{} to \AfterCut{}. In the other two queries the planner found a path only after correction.

We assessed driving time separately in rows 3 and 1, which use the same rotation estimator. Applying the bounded translation correction reduced mean time from \RawTime{} to \TeamTime~s, a saving of \RawDiff~s. Without correction, the UGV timed out twice on Difficult. With correction, it finished~all~18~drives.

\emph{Combined changes.} Would the aerial view still save time without all three measures? The savings need not add up because a late scan can change the path and subsequent views. In row 5 the UAV sends every full scan plus features. The UGV keeps the odometry rotation and measured translation.

One drive in row 5 timed out before the first stop on Moderate. Mean time reached \CombinedTime~s, above the \SoloTime~s for the UGV alone. On these routes, the UGV lost its time advantage despite receiving observations from the air.

\section{Conclusion}
We propose an air--ground cooperative perception method for mapping off-road traversability in GNSS-denied environments. The UAV saves bandwidth by sending one semantic point cloud for both registration and mapping. The robots allow for clock offsets when checking feedback age. To reduce the effect of camera--odometry timing errors, the UGV estimates the rotation between exposures by matching shared surfaces. The UGV then uses the displacement residual from the same fit to correct relative position errors before estimating ground height.

In simulation, the UGV started without a prior terrain map and used aerial observations to map traversability beyond obstacles. The simulator supplied local motion and relative displacement. On three Rural Australia routes, the UGV finished \SoloDone{} drives alone and \TeamDone{} with cooperative perception at 2~MB/s. With timeouts counted as 240~s, mean driving time fell by \SavedRate{}, from \SoloTime{} to \TeamTime~s. Shorter detours accounted for much of the saving. In RidgeForest, three solo collisions on one route accounted for most of the \RidgeRate{} reduction in scored time. We will test whether these gains persist in field trials with a real vehicle.

\IEEEtriggeratref{18}
\bibliographystyle{IEEEtran}
\bibliography{references}

@inproceedings{han_hppc,
 author={Yutao Han and Hubert Lin and Jacopo Banfi and Kavita Bala and Mark Campbell},
 title={{DeepSemanticHPPC}: Hypothesis-Based Planning over Uncertain Semantic Point Clouds},
 booktitle={Proc. IEEE Int. Conf. Robotics and Automation (ICRA)},
 year={2020}, pages={4252--4258}, doi={10.1109/ICRA40945.2020.9196828}}

@article{chen_rspmp,
 author={Denglong Chen and Mingxi Zhuang and Xunyu Zhong and Wenhong Wu and Qiang Liu},
 title={{RSPMP}: Real-Time Semantic Perception and Motion Planning for Autonomous Navigation of Unmanned Ground Vehicle in Off-Road Environments},
 journal={Applied Intelligence}, volume={53}, number={5}, pages={4979--4995},
 year={2023}, doi={10.1007/s10489-022-03283-z}}

@article{nishiwaki_orchard,
 author={Soki Nishiwaki and Shuhei Yoshida and Takanori Emaru},
 title={Orchard Navigation of {UGVs} Using {UAV-LiDAR}-Based Semantic Costmap},
 journal={Journal of Robotics and Mechatronics}, volume={38}, number={2}, pages={427--438},
 year={2026}, doi={10.20965/jrm.2026.p0427}}

@inproceedings{sharma,
 author={Vishnu D. Sharma and Maymoonah Toubeh and Lifeng Zhou and Pratap Tokekar},
 title={Risk-Aware Planning and Assignment for Ground Vehicles Using Uncertain Perception from Aerial Vehicles},
 booktitle={Proc. IEEE/RSJ Int. Conf. Intelligent Robots and Systems (IROS)},
 year={2020}, pages={11763--11769}, doi={10.1109/IROS45743.2020.9341075}}

@inproceedings{colag,
 author={Zhehan Li and Rui Mao and Nanhe Chen and Chao Xu and Fei Gao and Yanjun Cao},
 title={{ColAG}: A Collaborative Air-Ground Framework for Perception-Limited {UGVs}' Navigation},
 booktitle={Proc. IEEE Int. Conf. Robotics and Automation (ICRA)},
 year={2024}, pages={16781--16787}, doi={10.1109/ICRA57147.2024.10611264}}

@article{fankhauser,
 author={Peter Fankhauser and Michael Bloesch and Marco Hutter},
 title={Probabilistic Terrain Mapping for Mobile Robots With Uncertain Localization},
 journal={IEEE Robotics and Automation Letters},volume={3},number={4},pages={3019--3026},year={2018},
 doi={10.1109/LRA.2018.2849506}}

@article{peterson,
 author={John Peterson and Haseeb Chaudhry and Karim Abdelatty and John Bird and Kevin Kochersberger},
 title={Online Aerial Terrain Mapping for Ground Robot Navigation},
 journal={Sensors}, volume={18}, number={2}, pages={630}, year={2018}, doi={10.3390/s18020630}}

@article{achord,
 author={Maira Saboia and Lillian Clark and Vivek Thangavelu and Jeffrey A. Edlund and Kyohei Otsu and Gustavo J. Correa and Vivek Shankar Varadharajan and Angel Santamaria-Navarro and Thomas Touma and Amanda Bouman and Hovhannes Melikyan and Torkom Pailevanian and Sung-Kyun Kim and Avak Archanian and Tiago Stegun Vaquero and Giovanni Beltrame and Nils Napp and Gustavo Pessin and Ali-Akbar Agha-mohammadi},
 title={{ACHORD}: Communication-Aware Multi-Robot Coordination With Intermittent Connectivity},
 journal={IEEE Robotics and Automation Letters}, volume={7}, number={4}, pages={10184--10191},
 year={2022}, doi={10.1109/LRA.2022.3193240}}

@inproceedings{fortin,
 author={Jean-Michel Fortin and Olivier Gamache and William Fecteau and Effie Daum and William Larriv{\'e}e-Hardy and Fran{\c c}ois Pomerleau and Philippe Gigu{\`e}re},
 title={{UAV}-Assisted Self-Supervised Terrain Awareness for Off-Road Navigation},
 booktitle={Proc. IEEE Int. Conf. Robotics and Automation (ICRA)},year={2025},pages={1--7},doi={10.1109/ICRA55743.2025.11128050}}

@inproceedings{suthar,
 author={Harshil Suthar and Dipankar Maity},
 title={Where to Fly, What to Send: Communication-Aware Aerial Support for Ground Robots},
 booktitle={Proc. European Control Conference (ECC)},year={2026}, pages={2071--2077}}

@inproceedings{where,
 author={Yue Hu and Shaoheng Fang and Zixing Lei and Yiqi Zhong and Siheng Chen},
 title={{Where2comm}: Communication-Efficient Collaborative Perception via Spatial Confidence Maps},
 booktitle={Advances in Neural Information Processing Systems},volume={35},year={2022},pages={4874--4886},doi={10.52202/068431-0352}}

@article{dino,
 author={Oriane Sim{\'e}oni and Huy V. Vo and Maximilian Seitzer and Federico Baldassarre and Maxime Oquab and Cijo Jose and Vasil Khalidov and Marc Szafraniec and Seung Eun Yi and Michael Ramamonjisoa and Francisco Massa and Daniel Haziza and Luca Wehrstedt and Jianyuan Wang and Timoth{\'e}e Darcet and Th{\'e}o Moutakanni and Leonel Sentana and Claire Roberts and Andrea Vedaldi and Jamie Tolan and John Brandt and Camille Couprie and Julien Mairal and Herv{\'e} J{\'e}gou and Patrick Labatut and Piotr Bojanowski},
 title={{DINOv3}}, journal={Transactions on Machine Learning Research}, year={2026},
 url={https://openreview.net/forum?id=2NlGyqNjns}}

@inproceedings{pillars,
 author={Alex H. Lang and Sourabh Vora and Holger Caesar and Lubing Zhou and Jiong Yang and Oscar Beijbom},
 title={{PointPillars}: Fast Encoders for Object Detection From Point Clouds},
 booktitle={Proc. IEEE/CVF Conf. Computer Vision and Pattern Recognition (CVPR)},
 year={2019}, pages={12689--12697}, doi={10.1109/CVPR.2019.01298}}

@article{forestfix,
 author={Mihnea C{\u a}{\textcommabelow{t}}eanu and Maria Alexandra Moroianu},
 title={Performance Evaluation of Real-Time Kinematic Global Navigation Satellite System with Survey-Grade Receivers and Short Observation Times in Forested Areas},
 journal={Sensors}, volume={24}, number={19}, pages={6404}, year={2024}, doi={10.3390/s24196404}}

@inproceedings{coalign,
 author={Yifan Lu and Quanhao Li and Baoan Liu and Mehrdad Dianati and Chen Feng and Siheng Chen and Yanfeng Wang},
 title={Robust Collaborative {3D} Object Detection in Presence of Pose Errors},
 booktitle={Proc. IEEE Int. Conf. Robotics and Automation (ICRA)}, year={2023}, pages={4812--4818}, doi={10.1109/ICRA48891.2023.10160546}}

@inproceedings{v2u4real,
 author={Weijia Li and Haoen Xiang and Tianxu Wang and Shuaibing Wu and Qiming Xia and Cheng Wang and Chenglu Wen},
 title={{V2U4Real}: A Real-world Large-scale Dataset for Vehicle-to-{UAV} Cooperative Perception},
 booktitle={Proc. IEEE/CVF Conf. Computer Vision and Pattern Recognition (CVPR)}, year={2026}, pages={4728--4737}}

@inproceedings{qin_time,
 author={Tong Qin and Shaojie Shen},
 title={Online Temporal Calibration for Monocular Visual-Inertial Systems},
 booktitle={Proc. IEEE/RSJ Int. Conf. Intelligent Robots and Systems (IROS)},
 year={2018}, pages={3662--3669}, doi={10.1109/IROS.2018.8593603}}

@article{huai_mobile,
 author={Jianzhu Huai and Yuxin Shao and Yujia Zhang and Alper Yilmaz},
 title={A Low-Cost Portable Lidar-based Mobile Mapping System on an {Android} Smartphone},
 journal={ISPRS Annals of the Photogrammetry, Remote Sensing and Spatial Information Sciences},
 volume={X-G-2025}, pages={375--381}, year={2025},
 doi={10.5194/isprs-annals-X-G-2025-375-2025}}

@article{versavis,
 author={Florian Tschopp and Michael Riner and Marius Fehr and Lukas Bernreiter and Fadri Furrer and Tonci Novkovic and Andreas Pfrunder and Cesar Cadena and Roland Siegwart and Juan Nieto},
 title={{VersaVIS}---An Open Versatile Multi-Camera Visual-Inertial Sensor Suite},
 journal={Sensors}, volume={20}, number={5}, pages={1439}, year={2020}, doi={10.3390/s20051439}}

@article{smallgicp,
 author={Kenji Koide},
 title={{small\_gicp}: Efficient and parallel algorithms for point cloud registration},
 journal={Journal of Open Source Software}, volume={9}, number={100}, pages={6948},
 year={2024}, doi={10.21105/joss.06948}}

@inproceedings{lu_air,
 author={Weining Lu and Deer Bin and Lian Ma and Ming Ma and Zhihao Ma and Xiangyang Chen and Longfei Wang and Yixiao Feng and Zhouxian Jiang and Yongliang Shi and Bin Liang},
 title={Semi-Distributed Cross-Modal Air-Ground Relative Localization},
 booktitle={Proc. IEEE/RSJ Int. Conf. Intelligent Robots and Systems (IROS)},
 year={2025}, pages={4634--4640}, doi={10.1109/IROS60139.2025.11245976}}

@misc{samineni,
 author={Pranay Samineni and Adam Thorpe and John Chubick and Anand Balakrishnan and Christian Ellis and Swarat Chaudhuri and Ufuk Topcu},
 title={When to Ask for Help: Uncertainty-Triggered Aerial Refinement for Off-Road Navigation},
 howpublished={arXiv:2611.06702}, year={2026}, doi={10.48550/arXiv.2611.06702}}

@inproceedings{bluemmRelay,
 author={Christian Bluemm and Christoph Heller and Robert Weigel},
 title={{SDR OFDM} Waveform Design for a {UGV/UAV} Communication Scenario},
 booktitle={Proc. SDR'11-WInnComm-Europe}, pages={23--28}, year={2011}}

@article{papicRescue,
 author={Vladan Papi{\'c} and Petar {\v{S}}oli{\'c} and Ante Milan and Sven Gotovac and Miljenko Poli{\'c}},
 title={High-Resolution Image Transmission from {UAV} to Ground Station for Search and Rescue Missions Planning},
 journal={Applied Sciences},volume={11},number={5},pages={2105},year={2021},doi={10.3390/app11052105}}

@article{ntp,
 author={Andrzej Zankiewicz},
 title={Practical Analysis of {IEEE} 802.11n 2.4 {GHz} Communication Quality in the Context of {IoT} Devices Operating in an Area Shared with Modern {Wi-Fi} 6 and {Wi-Fi} 7 Networks},
 journal={Sensors},volume={26},number={17},pages={5352},year={2026},doi={10.3390/s26175352}}

@inproceedings{gicp,
 author={A. Segal and Dirk Haehnel and Sebastian Thrun},
 title={Generalized-{ICP}},booktitle={Proc. Robotics: Science and Systems (RSS)},
 year={2009},doi={10.15607/RSS.2009.V.021}}

@inproceedings{tremblay,
 author={Jean-Fran{\c c}ois Tremblay and Julie Alhosh and Louis Petit and Faraz Lotfi and Lara Landauro and David Meger},
 title={Topological Mapping for Traversability-Aware Long-Range Navigation in Off-Road Terrain},
 booktitle={Proc. IEEE Int. Conf. Robotics and Automation (ICRA)}, year={2025},
 pages={14850--14856}, doi={10.1109/ICRA55743.2025.11128536}}

@article{delmerico,
 author={Jeffrey Delmerico and Elias Mueggler and Julia Nitsch and Davide Scaramuzza},
 title={Active Autonomous Aerial Exploration for Ground Robot Path Planning},
 journal={IEEE Robotics and Automation Letters},volume={2},number={2},pages={664--671},year={2017},
 doi={10.1109/LRA.2017.2651163}}

@article{pace,
 author={Yudu Jiao and Tao Jiang and Zhilin Huang and Chunyuan Fu and Jiangshuai Huang},
 title={{PACE}: Proactive {UAV}-Assisted Collaborative Motion Planning for {UGV} Navigation Enhancement},
 journal={IEEE Robotics and Automation Letters},volume={11},number={4},pages={5238--5245},year={2026},
 doi={10.1109/LRA.2026.3669805}}

@inproceedings{forster,
 author={Christian Forster and Matia Pizzoli and Davide Scaramuzza},
 title={Air-Ground Localization and Map Augmentation Using Monocular Dense Reconstruction},
 booktitle={Proc. IEEE/RSJ Int. Conf. Intelligent Robots and Systems (IROS)},
 year={2013}, pages={3971--3978},doi={10.1109/IROS.2013.6696924}}

@inproceedings{yue,
 author={Yufeng Yue and Chunyang Zhao and Yuanzhe Wang and Yi Yang and Danwei Wang},
 title={Aerial-Ground Robots Collaborative {3D} Mapping in {GNSS}-Denied Environments},
 booktitle={Proc. IEEE Int. Conf. Robotics and Automation (ICRA)},
 year={2022}, pages={10041--10047},doi={10.1109/ICRA46639.2022.9812319}}

@misc{rural,
 author={{Andrew Svanberg Hamilton}}, title={{Rural Australia}},
 howpublished={Fab, Unreal Engine 5.2 environment}, note={Accessed Dec. 18, 2026},
 url={https://www.fab.com/listings/1c1467ce-a2f5-4be1-8988-9069f90a8571}}

@article{zhang_da,
 author={Mingjia Zhang and Huawei Liang and Pengfei Zhou},
 title={Cooperative Air--Ground Perception Framework for Drivable Area Detection Using Multi-Source Data Fusion},
 journal={Drones}, volume={10},number={2},pages={87},year={2026},doi={10.3390/drones10020087}}

@article{roadrunner,
 author={Manthan Patel and Jonas Frey and Deegan Atha and Patrick Spieler and Marco Hutter and Shehryar Khattak},
 title={{RoadRunner M\&M} -- Learning Multi-Range Multi-Resolution Traversability Maps for Autonomous Off-Road Navigation},
 journal={IEEE Robotics and Automation Letters}, volume={9},number={12},pages={11425--11432},year={2024},
 doi={10.1109/LRA.2024.3490404}}
\end{document}